\documentclass[letterpaper, 10 pt, conference]{ieeeconf}
\IEEEoverridecommandlockouts
\usepackage{cite}
\usepackage{amsmath,amssymb,amsfonts}
\usepackage{graphicx}
\usepackage{textcomp}
\usepackage{xcolor}

\newif\ifshowedits
\showeditsfalse

\newif\ifshowdiscussion
\showdiscussionfalse
\definecolor{discussioncolor}{RGB}{125,45,125}

\usepackage{algorithm}
\usepackage{algpseudocode}
\usepackage[font=small]{caption}
\usepackage{subcaption}
\usepackage{booktabs}
\usepackage{multirow}

\usepackage{hyperref}
\hypersetup{
    colorlinks=true,
    linkcolor=black,
    urlcolor=black
}

\renewcommand{\QED}{\QEDopen}

\usepackage{amsthm}

\newtheorem{problem}{Problem}

\theoremstyle{definition}
\newtheorem{definition}{Definition}

\theoremstyle{definition}
\newtheorem{assumption}{Assumption}

\theoremstyle{definition}
\newtheorem{observation}{Observation}

\theoremstyle{plain}
\newtheorem{lemma}{Lemma}

\theoremstyle{plain}
\newtheorem{theorem}{Theorem}

\theoremstyle{plain}

\theoremstyle{remark}

\def\BibTeX{{\rm B\kern-.05em{\sc i\kern-.025em b}\kern-.08em
    T\kern-.1667em\lower.7ex\hbox{E}\kern-.125emX}}

\begin{document}

\title{\huge Sample-Efficient Coverage of Pareto Fronts for Multi-Objective Robot Planning}

\author{Krishna Kalavadia, Nils Wilde, Yash Vardhan Pant, and Stephen L. Smith}

\maketitle

\begin{abstract}
In many scenarios, robot planning requires simultaneously optimizing multiple competing objectives. The Pareto front represents the optimal trade-offs among these objectives. However, computing the full Pareto front is often computationally intractable, motivating the problem of constructing a finite representative sample set. To address this challenge, we introduce a general sampling framework based on weighted maximum (WM) scalarization. Our proposed algorithm constructs a finite set of solutions that approximates the optimal WM cost for any scalarization weight vector in the feasible weight space. Under exact solves, we derive global upper and lower bounds on the optimal WM cost and provide an upper bound on the maximum WM cost error incurred by choosing from the sample set. Through extensive simulations across discrete and continuous multi-objective robot planning problems, we demonstrate the sample efficiency of our approach and its improved objective-space coverage relative to existing baselines.

\end{abstract}
\hfill 


\section{Introduction}
In many real-world applications, autonomous robots must optimize multiple, often conflicting objectives. Solving a multi-objective problem generally does not yield a single solution that optimizes all objectives simultaneously, but rather a set of \textit{Pareto-optimal} solutions that represent different trade-offs. A solution is Pareto-optimal if no single objective can be improved without worsening another \cite{branke_multiobjective_2008}.

Computing a complete representation of Pareto-optimal trade-offs can be computationally expensive, particularly when individual planning problems are difficult to solve. This motivates constructing a compact sample set of solutions with a quantitative bound on the approximation error. To construct these sample sets, we leverage scalarization to parameterize the trade-off space with a set of weight vectors that specify the relative importance of the objectives. Different scalarization weights can produce identical or similar solutions, leaving other trade-offs poorly represented. With a limited budget of planning queries, this motivates selecting weights adaptively and quantifying the additional scalarized cost incurred by choosing from the resulting sample set.

The resulting representation can support a decision maker in comparing trade-offs and selecting a planning solution or scalarization weights \cite{branke_multiobjective_2008}. It could also provide candidate solutions for preference-learning methods that infer preferences from user feedback \cite{sadigh_active_2017, wilde_active_2020}.

\begin{figure}[t]
    \centering

    \subfloat[Reference multi-objective solution set.]{
        \begin{minipage}{0.94\columnwidth}
            \centering
            \includegraphics[width=0.49\columnwidth]{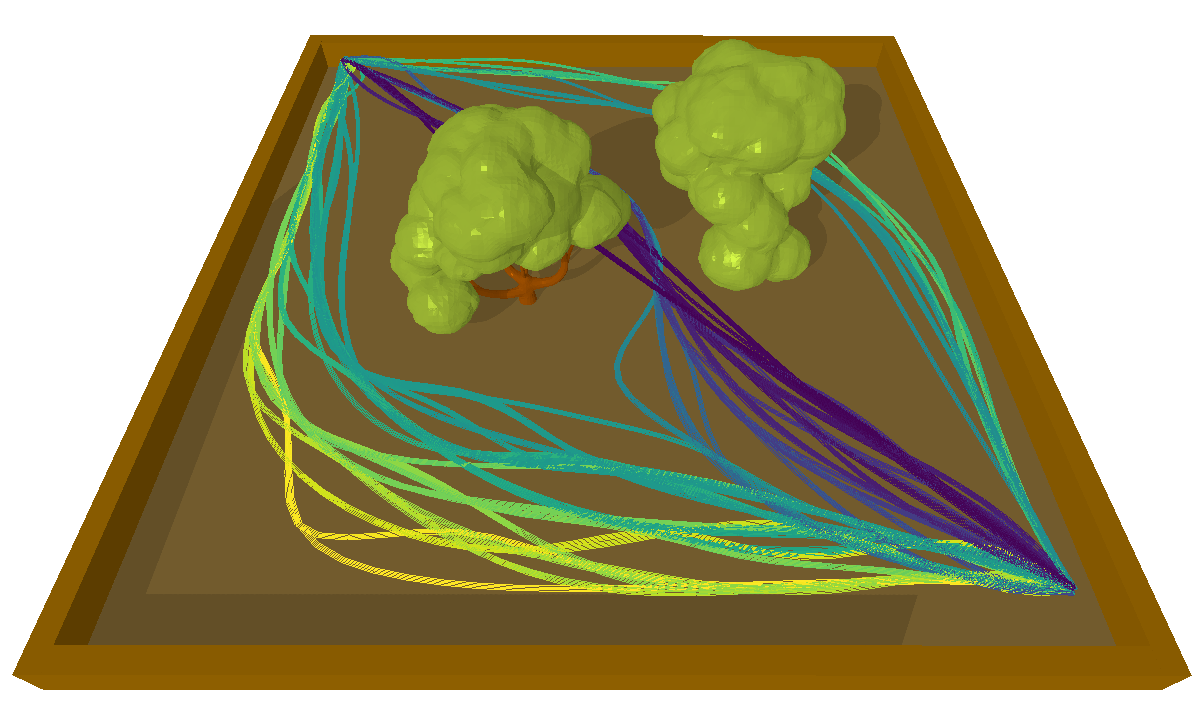}
            \hspace{0.02\columnwidth}
            \includegraphics[width=0.36\columnwidth]{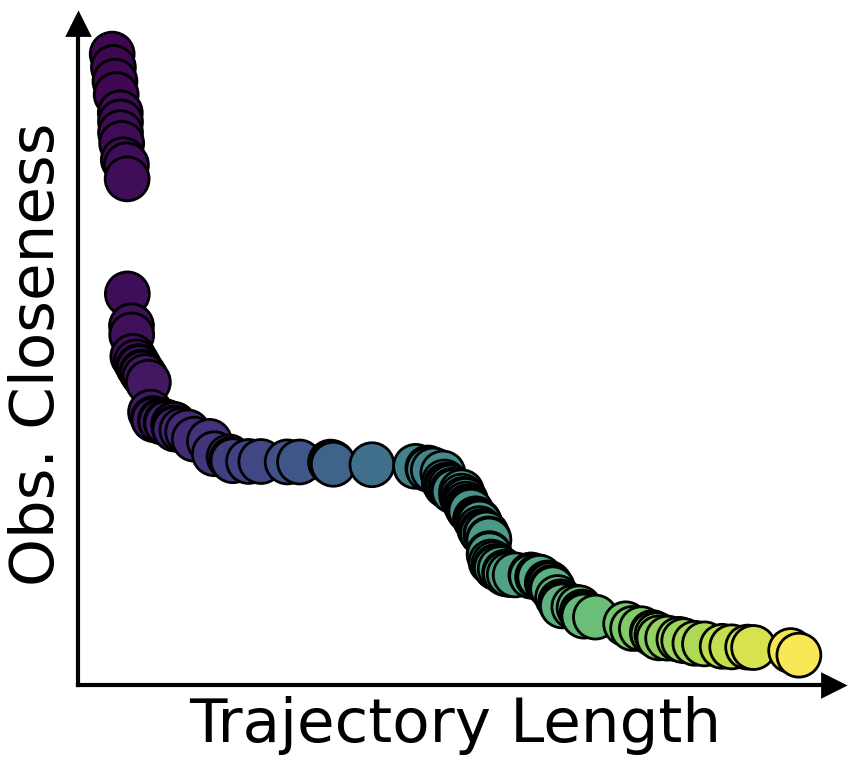}
        \end{minipage}
        \label{fig:outdoor_2obj_full}
    }

    \vspace{0.15em}

    \subfloat[Sampled multi-objective solution set with our proposed approach.]{
        \begin{minipage}{0.94\columnwidth}
            \centering
            \includegraphics[width=0.52\columnwidth]{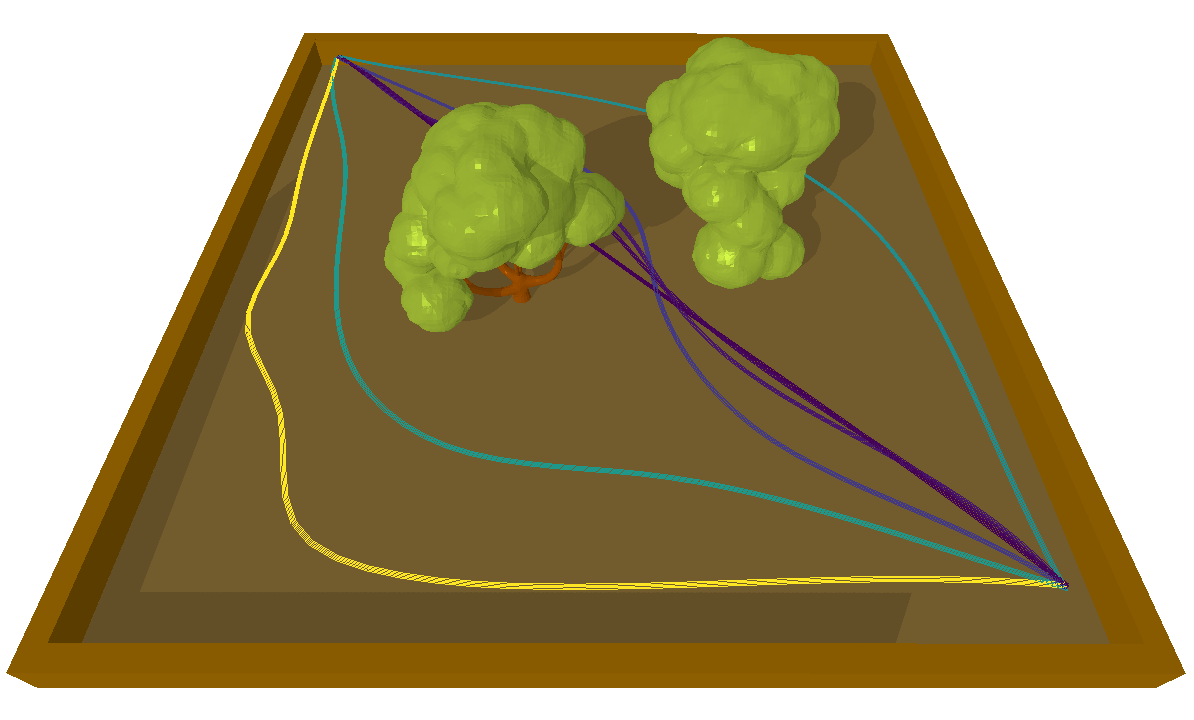}
            \hspace{0.02\columnwidth}
            \includegraphics[width=0.39\columnwidth]{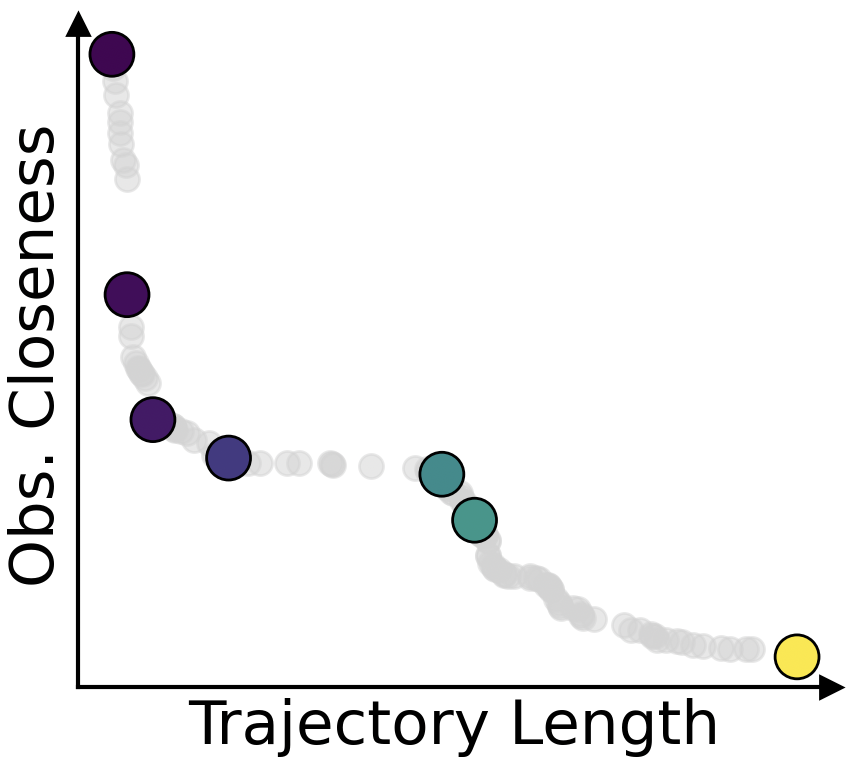}
        \end{minipage}
        \label{fig:outdoor_2obj_sample}
    }

    \caption{Solution sets for a robot navigating an outdoor environment while minimizing trajectory length and proximity to obstacles. The left column shows the Pareto-optimal trajectories, and the right column shows the corresponding Pareto front. The seven trajectories selected by our approach in (b) capture the main trade-offs present in the full reference set of 135 trajectories shown in (a).}
    \label{fig:outdoor_2obj}
\vspace{-2mm}
\end{figure}

In this paper, we present a novel algorithm that constructs a sample set that approximates the optimal scalarized cost corresponding to \textit{any} weight in the considered weight space. Figure \ref{fig:outdoor_2obj} illustrates our approach. Here, we compute trajectories between a start and an end point while optimizing for trajectory length and proximity to obstacles. In this example, our approach selects seven samples that capture the overall structure of the Pareto front and trajectory types. Crucially, our approach applies to both discrete and continuous multi-objective robot planning and, under exact solves, provides an upper bound at each iteration on the maximum error incurred by choosing from the sample set. This allows practitioners to terminate sampling once a desired approximation accuracy is guaranteed.

\subsection{Contributions} 
First, we propose an algorithm that computes a sample set of solutions representative of the Pareto front for any general multi-objective robot planning problem admitting exact weighted maximum (WM) solves. Second, we derive global upper and lower bounds on the optimal WM cost and show that their gap bounds the error incurred when approximating the optimal WM cost for \textit{any} feasible scalarization weight. Finally, through experiments spanning both discrete and continuous multi-objective problems, we demonstrate the sample efficiency of our approach, its improved coverage of the Pareto front, and the effectiveness of our derived bounds.

\subsection{Related Work}
\paragraph{Multi-Objective Planning in Robotics} Risk-aware rulebooks compare trajectories under uncertainty using risk measures and rule priorities \cite{wongpiromsarn_risk_aware_2026}, while lexicographic stochastic shortest-path formulations optimize objectives under a specified priority ordering \cite{zhang_lexicographic_2026}. However, these works address planning under specified preference structures. Our goal is to construct a compact set of solutions representing trade-offs across the full range of objective preferences.

Multi-objective problems are often tackled using weighted scalarization techniques. The most common approach is to take a weighted sum (WS) of objectives, which is used across a broad range of applications such as mobile robotics \cite{lu_motion_2020, xu_hybrid_traj_opt}, manipulator control \cite{chen_mls_manipulator}, autonomous driving \cite{levinson_towards_2011, lim_hybrid_2021}, and human-robot interaction \cite{sadigh_active_2017, wilde_active_2020}. However, the WS cannot return unsupported Pareto-optimal solutions \cite{branke_multiobjective_2008, wilde_scalarizing_2024}. Therefore, the WS can fail to capture important trade-offs and does not generally provide a complete solution to multi-objective optimization.

An alternative scalarization is the WM (weighted Chebyshev scalarization), which can return solutions in both convex and non-convex regions of the Pareto front. While its benefits are well established within the optimization literature \cite{branke_multiobjective_2008}, the WM has seen limited adoption within robotics. The authors of \cite{yi_morrf_2015} embed a WM cost function into sampling-based motion planners. The authors of \cite{wilde_scalarizing_2024} introduce a framework for solving WM planning problems in both discrete and continuous space applications. However, in discrete
multi-objective shortest-path problems, WM planning is computationally challenging, motivating the work of \cite{kalavadia_efficient_2026}, which introduces an efficient discrete WM solver. Given the limitations of the WS and recent progress in practical WM solvers, we adopt the WM cost to construct our sample sets.

\paragraph{Mapping Pareto Fronts}

One approach to approximating the Pareto front is to use population-based methods that iteratively update a set of candidate solutions using evolutionary methods \cite{luo_multi-objective_2023, zheng_gaussian_2024} or random walks \cite{lee_sampling_2018}. However, these approaches require a sufficiently large population and do not provide error bounds for the computed set. Reducing a large population to a smaller representative subset introduces a separate selection problem.

For multi-objective discrete shortest-path problems, approaches such as \cite{stewart_multiobjective_1991, mandow_multiobjective_2010} provide a complete mapping of the Pareto front; however, this is computationally difficult. The authors of \cite{zhang_pex_2022} address this by computing a sample set of solutions such that for any arbitrary Pareto-optimal solution, there exists a solution in the sample set that \(\epsilon\)-dominates it. While highly effective, \cite{zhang_pex_2022} is a specialized algorithm inherently restricted to discrete shortest-path formulations. Furthermore, the individual solutions computed are not guaranteed to be Pareto-optimal. Our work focuses on a more general problem. We generate sample sets for \textit{any} multi-objective problem admitting exact WM solves and ensure each sample is Pareto-optimal.

Closely related to our work is the approach proposed by \cite{botros-mrps}. The authors introduce a method based on the WS scalarization to produce an error-bounded sample set for any general multi-objective problem. They exploit the concavity of the optimal WS cost function to determine which weights to sample next. However, the WS cannot recover solutions in non-convex regions of the Pareto front and can therefore yield incomplete representations of the trade-off space. In contrast, our work uses the WM scalarization, which is Pareto-complete. In doing so, we lose the guarantee of concavity in the optimal cost function and therefore develop a fundamentally different construction for bounding error, which we use to generate a representative sample set.

\section{Problem Formulation}

We consider a general multi-objective robot planning problem. Our goal is to minimize a set of \(n\) objective functions \(f_1(s), \dots, f_n(s)\) over a set of feasible solutions \(\mathcal{S}\), where each \(f_{i}:\mathcal{S}\to\mathbb{R}_{\geq0}\) is bounded by some constant \(B \in \mathbb{R}_{>0}\). The multi-objective optimization problem is formulated as 
\begin{equation}
    \min_{s \in \mathcal{S}} \; \bigl(f_1(s), f_2(s), \dots, f_n(s)\bigr).
    \label{eq:moo_problem}
\end{equation}
To define optimality for this vector-valued objective, we compare solutions through their objective vectors. We use the following notion of Pareto dominance.

\begin{definition}[Dominance] 
Consider two solutions \(s_1, s_2 \in \mathcal{S}\). Solution \(s_1\) \textit{dominates} \(s_2\) if for all \(i\in\{1,\dots,n\}\), \(f_{i}(s_1)\le f_{i}(s_2)\) and there exists at least one \(j\in\{1,\dots,n\}\) where \(f_{j}(s_1)<f_{j}(s_2)\). Furthermore, solution \(s_1\) \textit{strictly dominates} \(s_2\) if for all \(i\in\{1,\dots,n\}\), \(f_{i}(s_1)<f_{i}(s_2)\).
\end{definition}

\begin{definition}[Pareto-optimality]\label{def:pareto} 
A solution \(s \in \mathcal{S}\) to \eqref{eq:moo_problem} is \textit{Pareto-optimal} if it is not dominated by any other solution in the feasible set. A solution \(s^* \in \mathcal{S}\) is \textit{weakly Pareto-optimal} if it is not strictly dominated by any other solution. The set of all Pareto-optimal solutions is the \textit{Pareto set}; its objective vectors form the \textit{Pareto front}. A scalarization is \textit{Pareto-complete} if it can return all Pareto-optimal solutions.
\end{definition}

To parameterize trade-offs between objectives, our approach is to scalarize \eqref{eq:moo_problem} using a scalarization weight vector \(\mathbf{w} =(w_1,\dots,w_n)\). We define the set of weights as \(\mathcal{W} = \left\{ \mathbf{w} \in \mathbb{R}^n \;\middle|\; \sum_{i=1}^n w_i = 1, \; w_i \ge \epsilon \right\}\), where \(0 < \epsilon < \frac{1}{n}\) is a sufficiently small constant to ensure all objectives are considered and \(\mathcal{W}\) is non-degenerate.

Positive weighted sums can only return supported Pareto points and may miss important trade-offs \cite{branke_multiobjective_2008, wilde_scalarizing_2024}. Therefore, we leverage the WM scalarization \cite{branke_multiobjective_2008, wilde_scalarizing_2024}. We note that a fixed positive weight floor may exclude some Pareto-optimal objective vectors; therefore, all guarantees in this work are over the specified domain \(\mathcal{W}\). The WM cost of a solution \(s\) evaluated under the weights \(\mathbf{w}\) is defined as
\begin{equation}
    c(s, \mathbf{w}) = \max_i \; w_i\,f_i(s).
    \label{eq:wm_cost}
\end{equation}
For a given weight vector \(\mathbf{w}\), solving the WM scalarization of \eqref{eq:moo_problem} involves minimizing the WM cost over the feasible set, yielding the optimal cost function
\begin{equation}
    u(\mathbf{w}) = \min_{s \in \mathcal{S}} \; c(s, \mathbf{w}).
    \label{eq:wm_problem}
\end{equation}
For each weight \(\mathbf{w}\), we select an optimal WM solution \(s^*(\mathbf{w})\in \arg \min_{s \in \mathcal{S}} \; c(s, \mathbf{w})\). We define \(\mathcal{S}_{PO} \subseteq \mathcal{S}\) as the set of all Pareto-optimal solutions. The WM cost in \eqref{eq:wm_cost} can yield solutions that are only \textit{weakly} Pareto-optimal. To address this, one may minimize \(\sum_i f_i(s)\) among the WM minimizers \cite{steuer1983interactive}. This lexicographic rule selects a Pareto-optimal WM minimizer, whereas a fixed additive augmentation may select a Pareto-optimal solution with a higher WM cost. For our analysis, we define \(s^*(\mathbf{w})\) as a Pareto-optimal solution that minimizes \eqref{eq:wm_cost}, and we assume our solver correctly handles \textit{weak} Pareto-optimality.
\begin{assumption}\label{assum:exact_solver}
We assume access to an optimal solver for the unaugmented WM problem defined in \eqref{eq:wm_problem}.
\end{assumption}

Computing \(s^*(\mathbf{w})\) for every possible scalarization weight is intractable in practice. Therefore, our goal is to generate a finite sample set of solutions \(\mathcal{S}_\Omega \subseteq \mathcal{S}_{PO}\) that are representative of the trade-off space. To do this, we compute a corresponding sample set of weights \(\mathcal{W}_\Omega \subset \mathcal{W}\) that generate these solutions. We want to ensure that for any \(\mathbf{w} \in \mathcal{W}\) there exists \(\mathbf{w}' \in \mathcal{W}_\Omega\) such that \(s^*(\mathbf{w}') \in \mathcal{S}_\Omega\) has a WM cost that closely approximates \(u(\mathbf{w})\). Following \cite{botros-mrps}, we formalize the error of using one solution to approximate another as \textit{regret}.

\begin{definition}[Regret]\label{def:regret} 
Given two weights \(\mathbf{w}', \mathbf{w} \in \mathcal{W}\), the regret of using \(\mathbf{w}'\) to approximate \(\mathbf{w}\) is 
\begin{equation*}
    r(\mathbf{w}' \;|\; \mathbf{w}) = c(s^*(\mathbf{w}'), \mathbf{w}) \;-\; u(\mathbf{w}).
\end{equation*}
Observe that \(r(\mathbf{w}' \;|\; \mathbf{w}) \geq 0\) since \(u(\mathbf{w})\) is by definition the optimal cost for the weight \(\mathbf{w}\) \cite{botros-mrps}.
\end{definition}

To generate \(\mathcal{S}_\Omega \subset \mathcal{S}_{PO}\), we compute \(\mathcal{W}_\Omega \subset \mathcal{W}\) by minimizing the regret of the worst-represented weight in \(\mathcal{W}\). 

\begin{problem}
Given an integer query budget \(K\), find a finite set of weights \(\mathcal{W}_\Omega \subset \mathcal{W}\) that minimizes the worst-case regret:
\begin{equation*}
\begin{aligned}
    \min_{\mathcal{W}_\Omega} \quad & \max_{\mathbf{w} \in \mathcal{W}} \min_{\mathbf{w}' \in \mathcal{W}_\Omega} r(\mathbf{w}' \mid \mathbf{w}) \\
    \textrm{s.t.} \quad & 1 \le |\mathcal{W}_\Omega| \le K.
\end{aligned}
\end{equation*}
\label{prob:minmax_regret}
\end{problem}
The high-level structure of our problem follows from the formulation presented in \cite{botros-mrps}, which relies on the concavity of the optimal WS cost function. Here, we define the problem under the WM scalarization, as it can yield a richer set of solutions that describe the trade-offs between objectives. However, moving from the WS to the WM removes the guarantee that \(u(\mathbf{w})\) is concave, which changes the fundamental geometry of the problem. In the next section, we develop a novel construction to globally bound \(u(\mathbf{w})\) and formulate an exact MILP to find poorly represented weights.

\section{Approach}

We begin with an analysis of the optimal cost function \(u(\mathbf{w})\) and the cost function for a fixed solution, \(c(s, \mathbf{w})\).

\begin{observation}[]\label{obs:convex-fixed-cost} 
For a fixed solution \(s\), the cost \(c(s, \mathbf{w})\) is convex in \(\mathbf{w}\), since each \(w_if_i\) is affine in \(\mathbf{w}\) and the pointwise maximum of a set of affine functions is convex \cite[Ch. 3, Sec. 3.2.3]{boyd2004convex}.
\end{observation}

\begin{observation}[]\label{obs:non-convex-opt-cost} \(u(\mathbf{w})\) is not guaranteed to be convex in \(\mathbf{w}\). By Observation \ref{obs:convex-fixed-cost}, we have that \(c(s, \mathbf{w})\) is convex. The pointwise minimum of a set of convex functions does not preserve convexity \cite[Ch. 1, Sec. 1.2]{lucchetti_convexity_2006}.
\end{observation}

Consider fixing a solution \(s^*\) optimized for some weight \(\mathbf{w}'\) and varying the weight vector across \(\mathcal{W}\). By Observation \ref{obs:convex-fixed-cost}, \(c(s^*(\mathbf{w}'), \mathbf{w})\) is a convex function that describes the cost of \(s^*(\mathbf{w}')\) when evaluated under any weight vector \(\mathbf{w} \in \mathcal{W}\).

\begin{figure}[t]
  \centering

  \includegraphics[width=0.47\columnwidth]{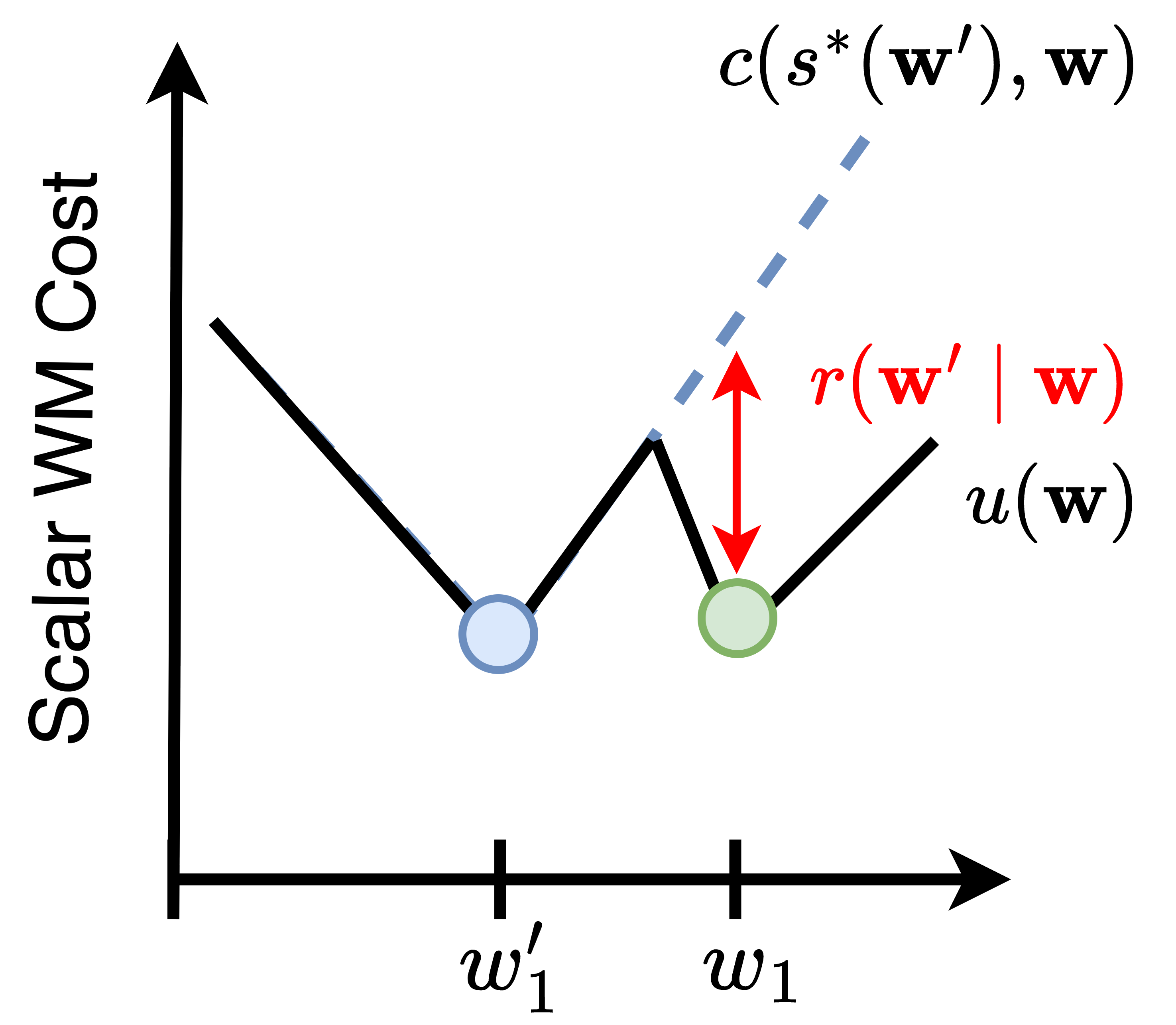}
  \caption{The regret of using \(s^*(\mathbf{w}')\) (blue circle) to approximate \(s^*(\mathbf{w})\) (green circle) is the gap between \(u(\mathbf{w})\) (black curve) and \(c(s^*(\mathbf{w}'), \mathbf{w})\) (blue curve) at \(\mathbf{w}\).}
  \label{fig:regret_vis}
  \label{fig:geometry_wm}
\vspace{-2mm}
\end{figure}

\begin{observation}[]\label{obs:regret-vis} 
Geometrically, regret \(r(\mathbf{w}' \;|\; \mathbf{w})\) represents the gap in scalar cost between \(u(\mathbf{w})\) and \(c(s^*(\mathbf{w}'), \mathbf{w})\) at \(\mathbf{w}\) (see Figure \ref{fig:regret_vis}).
\end{observation}

Solving Problem \ref{prob:minmax_regret} involves choosing \(K\) solutions such that the lower envelope of their cost functions, \(c(s, \mathbf{w})\), minimizes the maximum gap to \(u(\mathbf{w})\) across \(\mathcal{W}\). However, solving Problem \ref{prob:minmax_regret} directly is difficult for two reasons. First, the term \(\max_{\mathbf{w} \in \mathcal{W}} \min_{\mathbf{w}' \in \mathcal{W}_\Omega} r(\mathbf{w}' \mid \mathbf{w})\) evaluates the regret of the worst-represented weight \(\mathbf{w} \in \mathcal{W}\) by the samples in \(\mathcal{W}_\Omega\). This requires knowing \(u(\mathbf{w})\) over a continuous domain. Second, the outer minimization requires simultaneously selecting \(K\) weights while minimizing the maximum approximation error. To address these challenges, we apply the high-level strategy proposed in \cite{botros-mrps}. We replace the unknown regret with a computable bounded regret gap and iteratively sample the weight at which this gap is maximized.

\subsection{Bounding the Optimal Cost Function}
\label{sec:bounding_opt_cost}
To address the first source of difficulty, we derive bounds for \(u(\mathbf{w})\) using the solutions and optimal costs from our known sample set. This provides a computable upper bound on worst-case regret without exhaustively querying \(u(\mathbf{w})\).

Recall that for a solution \(s^*(\mathbf{w}')\) generated by a sample weight \(\mathbf{w}'\), the cost function \(c(s^*(\mathbf{w}'), \mathbf{w})\) is the pointwise maximum of \(n\) affine functions. Note that since all weights must sum to one, we have \(n - 1\) free weight coordinates, giving the affine terms \(w_i f_i(s^*(\mathbf{w}'))\) for \(i \in \{1, \dots, n-1\}\), and one dependent affine function \((1-\sum_{j=1}^{n-1} w_j)f_n(s^*(\mathbf{w}'))\).

We begin by deriving an upper bound on \(u(\mathbf{w})\). Consider evaluating a solution \(s^*(\mathbf{w}')\) at another weight \(\mathbf{w}\). While \(c(s^*(\mathbf{w}'), \mathbf{w})\) may no longer be an optimal cost at \(\mathbf{w}\), it cannot be less than \(u(\mathbf{w})\).

\begin{lemma}[Upper Bound]\label{lem:lemma1}
For any weights \(\mathbf{w}, \mathbf{w}' \in \mathcal{W}\),
\begin{equation*}
u(\mathbf{w}) \le c(s^*(\mathbf{w}'), \mathbf{w}).
\end{equation*}
\end{lemma} 

\begin{proof}
Let us assume, for the sake of contradiction, that there exists a weight \(\mathbf{w} \in \mathcal{W}\) such that \(u(\mathbf{w}) > c(s^*(\mathbf{w}'), \mathbf{w})\). Then, \( r(\mathbf{w}' \mid \mathbf{w}) = c(s^*(\mathbf{w}'), \mathbf{w}) - u(\mathbf{w}) < 0\). This contradicts Definition \ref{def:regret}, which states \(r(\mathbf{w}' \mid \mathbf{w}) \geq 0\). 
\end{proof}

The optimal cost at a sampled weight can also be used to derive a lower bound. For any \(\mathbf{w} \in \mathcal{W}\), scaling \(u(\mathbf{w}')\) by the minimum coordinate-wise ratio between \(\mathbf w\) and \(\mathbf w'\) yields a lower bound on \(u(\mathbf{w})\).

\begin{lemma}[Lower Bound]\label{lem:scalar_bound}
Let \(\mathbf{w}' \in \mathcal{W}\) be a sampled weight with known optimal cost \(u(\mathbf{w}')\). For any weight \(\mathbf{w} \in \mathcal{W}\),
\begin{equation*}
u(\mathbf{w}) \ge \left( \min_{i=1,\dots,n} \frac{w_i}{{w}'_i} \right) u(\mathbf{w}').
\end{equation*}
\end{lemma}

\begin{proof}
Let us define \(\alpha = \min_{i} \frac{w_i}{{w}'_i}\). Since weights are strictly positive, \(\alpha > 0\). By definition of the minimum, we have \({w}'_i \le \frac{w_i}{\alpha}\). Now, let \(s^*(\mathbf{w})\) be an optimal solution for some arbitrary \(\mathbf{w} \in \mathcal{W}\). Since \(u(\mathbf{w}')\) is the optimal cost at \(\mathbf{w}'\),
\begin{equation*}
    u(\mathbf{w}') \le c(s^*(\mathbf w), \mathbf{w}') = \max_i w_i' f_i(s^*(\mathbf w)).
\end{equation*}
Using \({w}'_i \le \frac{w_i}{\alpha}\) and factoring out the positive constant \(\frac{1}{\alpha}\), we obtain 
\begin{equation*}
    u(\mathbf{w}') \le \frac{1}{\alpha} \max_i w_i f_i(s^*(\mathbf w)) = \frac{1}{\alpha}u(\mathbf{w}).
\end{equation*}
Rearranging yields \(u(\mathbf{w}) \geq \alpha u(\mathbf{w}')\).
\end{proof}

We now construct upper and lower bounds on \(u(\mathbf{w})\) using the queried solutions and their optimal costs. We define an upper bound on \(u(\mathbf{w})\), denoted \(U_{\Omega}(\mathbf{w})\), as the lower envelope of the bounds in Lemma~\ref{lem:lemma1}:
\begin{equation}
    U_{\Omega}(\mathbf{w})
    = \min_{\mathbf{w}' \in \mathcal{W}_\Omega}
    \left(
        \max_{i=1,\dots,n}
        \{w_i f_i(s^*(\mathbf{w}'))\}
    \right).
    \label{eq:ub_u}
\end{equation}
We define a lower bound on \(u(\mathbf{w})\), denoted \(L_{\Omega}(\mathbf{w})\), as the upper envelope of the bounds in Lemma~\ref{lem:scalar_bound}:
\begin{equation}
    L_{\Omega}(\mathbf{w}) = \max_{\mathbf{w}' \in \mathcal{W}_\Omega} \biggl[ \left( \min_{i=1,\dots,n} \frac{w_i}{w'_i} \right) u(\mathbf{w}') \biggr].
\label{eq:lb_u}
\end{equation}
These bounds satisfy \(L_{\Omega}(\mathbf{w})\le u(\mathbf{w})\le U_{\Omega}(\mathbf{w})\) throughout \(\mathcal{W}\). At each sampled weight \(\mathbf{w}'\), both bounds equal \(u(\mathbf{w}')\), so their gap is zero.

The evaluation of maximum regret given \(\mathcal{W}_\Omega\)\, involves the unknown function \(u(\mathbf{w})\) over a continuous domain. To avoid this, we construct an upper bound on regret to optimize. Instead of using \(u(\mathbf{w})\) to compute regret, we use \eqref{eq:lb_u}, yielding

\begin{equation*}
    \max_{\mathbf{w} \in \mathcal{W}} \min_{\mathbf{w}' \in \mathcal{W}_\Omega} \bigl[ c(s^*(\mathbf{w}'), \mathbf{w}) \;-\; L_{\Omega}(\mathbf{w}) \bigr].
\end{equation*}
Observe that the inner minimization only applies to \(c(s^*(\mathbf{w}'), \mathbf{w})\), whose minimum is equivalent to \(U_{\Omega}(\mathbf{w})\) in \eqref{eq:ub_u}. Therefore, the expression reduces to
\begin{equation}
    \quad \max_{\mathbf{w} \in \mathcal{W}} \;\; \bigl[ U_{\Omega}(\mathbf{w}) - L_{\Omega}(\mathbf{w}) \bigr].
\label{eq:bounded-minimax-regret}
\end{equation}

We denote \eqref{eq:bounded-minimax-regret} as the maximum bounded regret of \(\mathcal{W}_\Omega\). In the following theorem, we formalize that this quantity provides an upper bound on the true maximum regret. 

\begin{theorem}[Upper Bound on Regret]\label{thm:upper_bound_regret}
For any finite nonempty sample set of weights \(\mathcal{W}_\Omega \subset \mathcal{W}\), 
\begin{equation*}
    \max_{\mathbf{w} \in \mathcal{W}} \min_{\mathbf{w}' \in \mathcal{W}_\Omega} r(\mathbf{w}' \mid \mathbf{w}) \leq \max_{\mathbf{w} \in \mathcal{W}} \;\; \bigl[ U_{\Omega}(\mathbf{w}) - L_{\Omega}(\mathbf{w}) \bigr].
\end{equation*}
\end{theorem}

\begin{proof}
We seek to bound \(\max_{\mathbf{w} \in \mathcal{W}} \min_{\mathbf{w}' \in \mathcal{W}_\Omega} r(\mathbf{w}' \mid \mathbf{w})\). By Definition \ref{def:regret} and replacing \(\min_{\mathbf{w}' \in \mathcal{W}_\Omega} c(s^*(\mathbf{w}'), \mathbf{w})\) with \(U_{\Omega}(\mathbf{w})\), we have
\[
\max_{\mathbf{w} \in \mathcal{W}} \bigl[U_{\Omega}(\mathbf{w})- u(\mathbf{w}) \bigr].
\]
By Lemma~\ref{lem:scalar_bound} and \eqref{eq:lb_u}, \(u(\mathbf{w}) \geq L_{\Omega}(\mathbf{w}) \;, \forall \; \mathbf{w} \in \mathcal{W} \). Substituting \(L_{\Omega}(\mathbf{w})\) into our maximum regret equation yields the required upper bound on regret
\[
\max_{\mathbf{w} \in \mathcal{W}} \bigl[U_{\Omega}(\mathbf{w}) - u(\mathbf{w}) \bigr] \leq \max_{\mathbf{w} \in \mathcal{W}} \bigl[U_{\Omega}(\mathbf{w})- L_{\Omega}(\mathbf{w}) \bigr].
\]
\end{proof}

\subsection{Greedy Selection Strategy}
To address the second source of difficulty of simultaneously selecting \(K\) weights, we adopt a greedy selection strategy. We iteratively add weights to \(\mathcal{W}_\Omega\) by targeting regions of \(\mathcal{W}\) with the highest bounded regret. Let
\begin{equation}
    g(\mathbf{w}) = U_{\Omega}(\mathbf{w}) - L_{\Omega}(\mathbf{w}).
\label{eq:gap_U-L}
\end{equation}
At each iteration, we select the weight that maximizes \(g(\mathbf{w})\), compute its solution and add it to our sample set. Although this strategy does not guarantee optimality for a fixed budget \(K\), our analysis bounds the regret of the returned sample set.

\section{Algorithm Description}
\label{sec:wm_mrps}
\begin{figure}[t]
    \centering

    \subfloat[Our goal is to approximate \(u(\mathbf{w})\) with a sample set of weights.]{%
        \begin{minipage}{\columnwidth}
            \centering
            \includegraphics[width=0.49\linewidth]{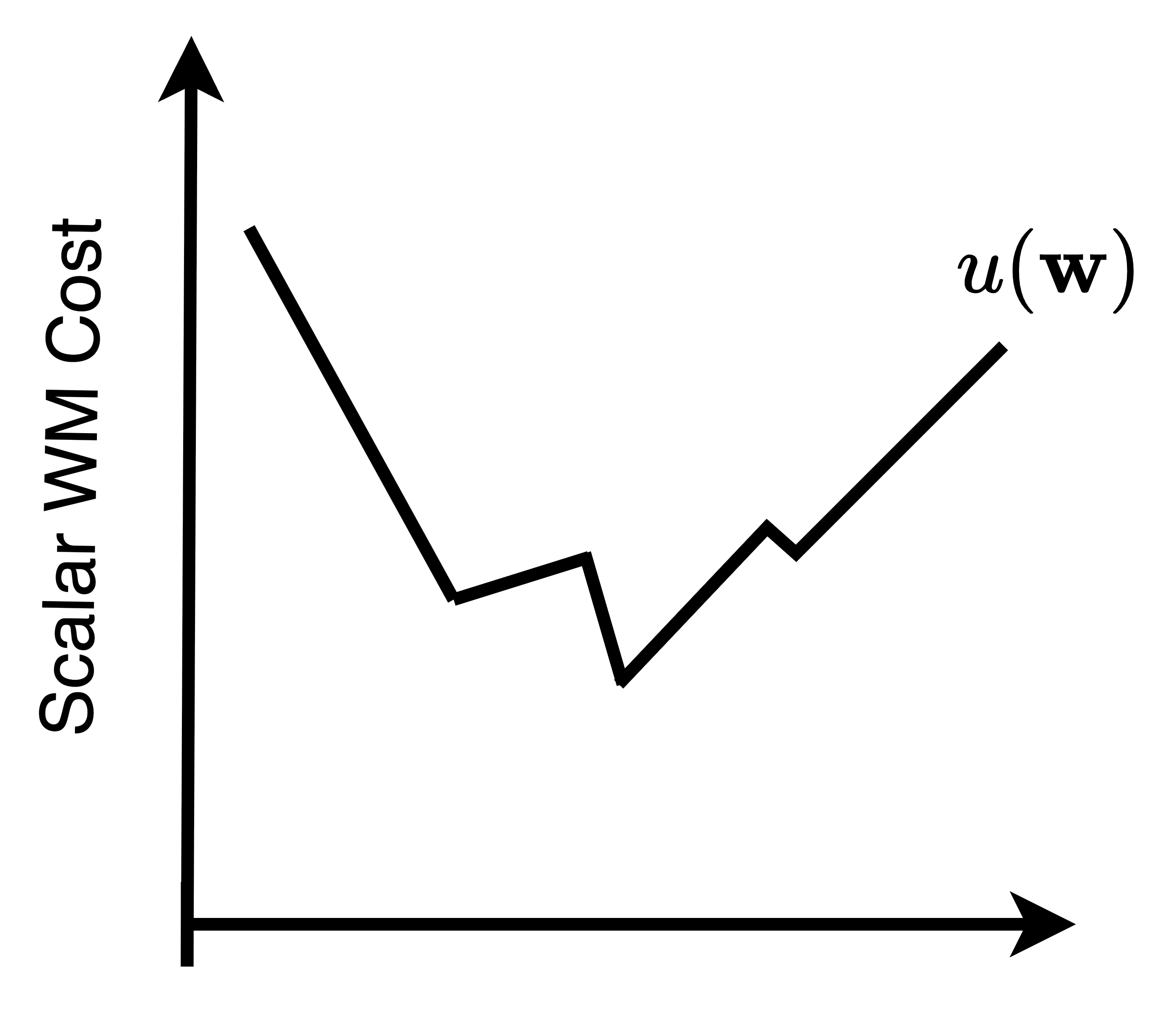}
        \end{minipage}%
        \label{fig:sampling_behaviour_a}%
    }


    \subfloat[Initialization and first iteration]{%
        \begin{minipage}{\columnwidth}
            \centering
            \includegraphics[width=0.49\linewidth]{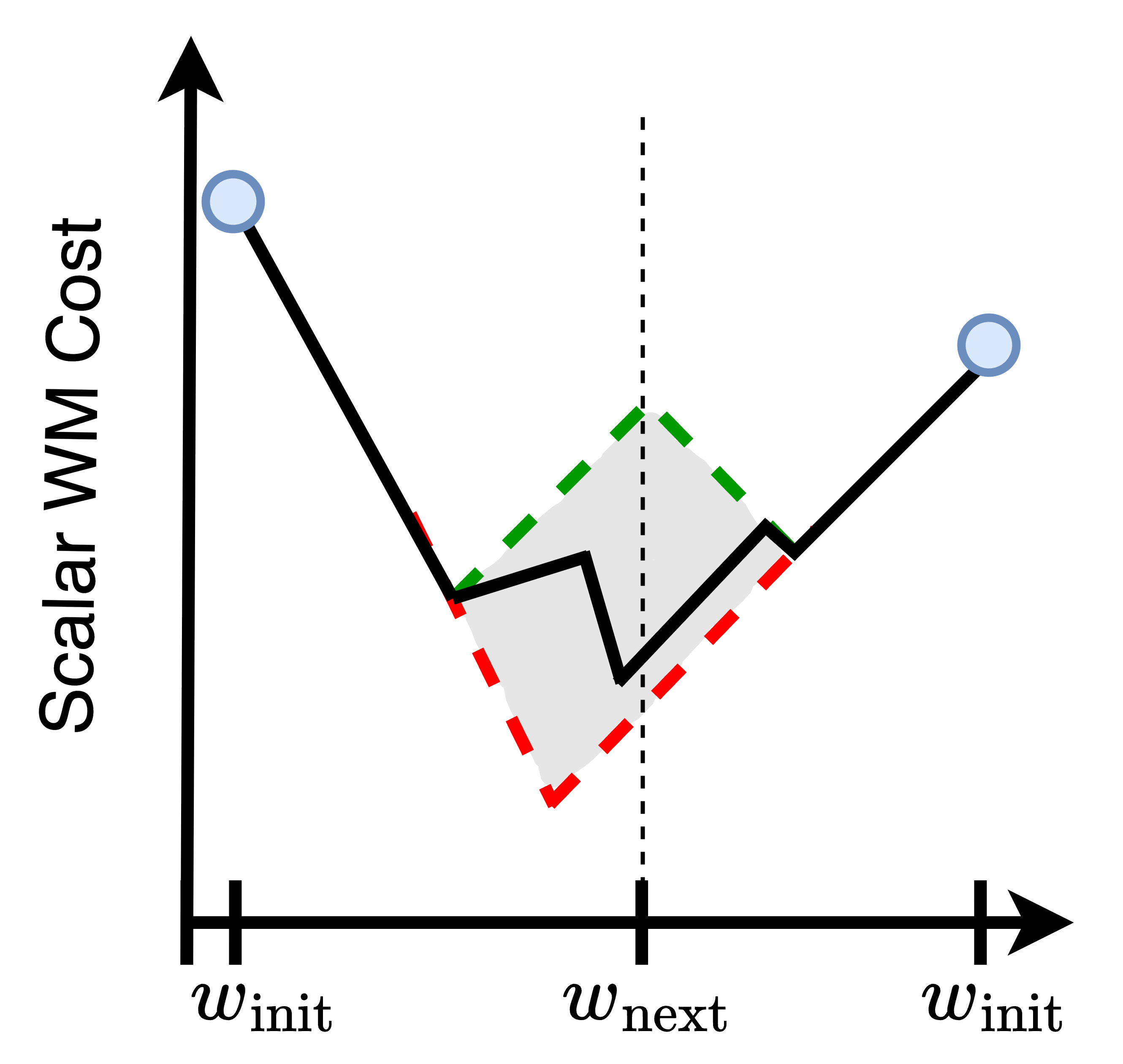}
        \end{minipage}%
        \label{fig:sampling_behaviour_b}%
    }

    \par\vspace{0.1em}

    \subfloat[Second iteration]{%
        \begin{minipage}{\columnwidth}
            \centering
            \includegraphics[width=0.49\linewidth]{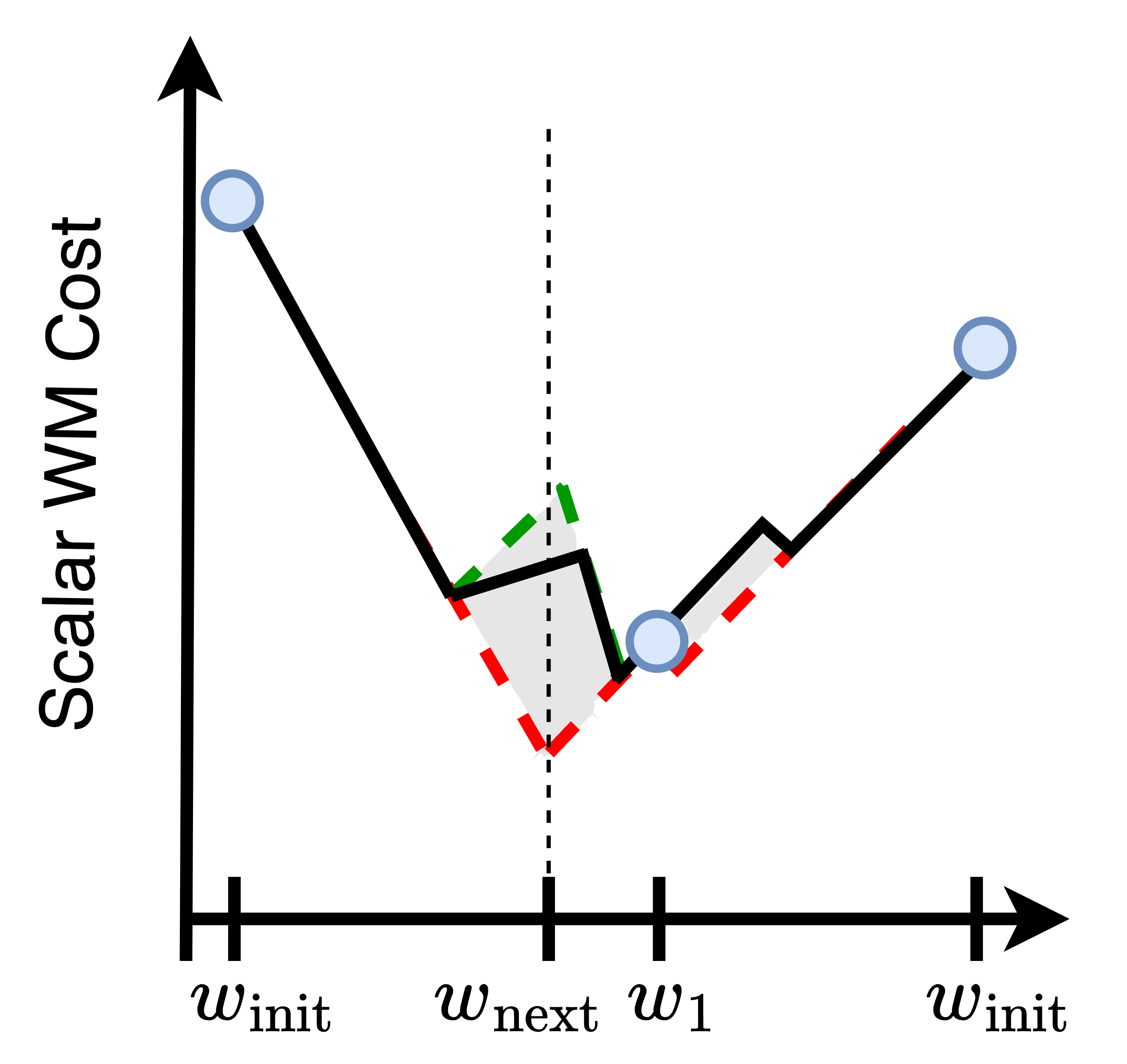}
        \end{minipage}%
        \label{fig:sampling_behaviour_c}%
    }

    \caption{Illustration of the sampling behaviour of the proposed algorithm. The upper and lower bounds of our sample set are shown in green and red, respectively. The grey region between the bounds shows where \(u(\mathbf{w})\) may lie given the current samples.}
    \label{fig:sampling_behaviour}
    \vspace{-2mm}
\end{figure}

We now present our greedy approach to Problem \ref{prob:minmax_regret}. We iteratively build \(\mathcal{W}_\Omega\) and bound its maximum regret. 

\subsection{WM Minimum Regret Pareto Sampling (WM-MRPS)}
Given a budget of \(K\) planning queries and the number of objectives \(n\), we compute a representative sample set of solutions and return an upper bound on the maximum regret of that set, which we denote by \(\bar{R}_{\text{max}} = \max_{\mathbf{w} \in \mathcal{W}} g(\mathbf{w})\).

The algorithm begins by initializing \(\mathcal{W}_\Omega\) with the standard basis vectors \(\mathbf{e}_i\) of \(\mathbb{R}^n\) (applying a small perturbation \(\epsilon\) to ensure positivity) and populating \(\mathcal{S}_\Omega\) with their corresponding solutions. Note that we assume \(K \geq n\).
First, we identify the weight vector \(\mathbf{w}_{\text{next}}\) that exhibits maximum bounded regret by maximizing \eqref{eq:gap_U-L} (line 5 in Algorithm \ref{alg:wm‐mrps}). Second, we query our solver at \(\mathbf{w}_{\text{next}}\) to obtain a new Pareto-optimal solution \(s^*(\mathbf{w}_{\text{next}})\) (line 9). Finally, we add \(s^*(\mathbf{w}_{\text{next}})\) and \(\mathbf{w}_{\text{next}}\) to our tracking sets, \(\mathcal{S}_\Omega\) and \(\mathcal{W}_\Omega\) (lines 10 and 11). In addition to \(\mathcal{S}_\Omega\) and \(\mathcal{W}_\Omega\), we also maintain a query history \(\mathcal H = \left[(\mathbf w_k,s_k)\right]_{k=1}^{m} \), where \(m\) denotes the number of solver queries. Thus, if multiple sampled weights return the same solution, then it appears once in \(\mathcal{S}_\Omega\), but all weight-solution pairs are kept in \(\mathcal{H}\), so that the lower bound in \eqref{eq:lb_u} retains the optimal cost at every queried weight. 

Figure \ref{fig:sampling_behaviour} shows the first two iterations of WM-MRPS. After initializing the sample with the two extreme weights, WM-MRPS selects \(\mathbf{w}_{\text{next}}\) where the gap between the upper and lower bounds is largest (Figure~\ref{fig:sampling_behaviour_b}). Solving the WM problem at this weight closes the gap there, and the next iteration targets the largest remaining gap (Figure~\ref{fig:sampling_behaviour_c}).

\begin{algorithm}[t]
\caption{WM‐MRPS}\label{alg:wm‐mrps}
\begin{algorithmic}[1]
\renewcommand{\algorithmicrequire}{\textbf{Input:}}
\renewcommand{\algorithmicensure}{\textbf{Output:}}
\algrenewtext{If}[1]{\algorithmicif\ #1\ \algorithmicthen}
\algrenewtext{EndIf}{\algorithmicend\ \algorithmicif}
\Require Budget $K$, number of objectives $n$
\Ensure Sampled weights $\mathcal{W}_\Omega$, corresponding sampled solutions $\mathcal{S}_\Omega$, maximum bounded regret $\bar{R}_{\max}$
    \State $\mathcal{W}_\Omega \gets \left\{ (1 - n\epsilon)\mathbf{e}_i + \mathbf{1}\epsilon \;\middle|\; i \in \{1, \dots, n\} \right\}$
    \State $\mathcal{H} \gets \left[ (\mathbf{w}, \textsc{ExactSolver}(\mathbf{w})) \mid \mathbf{w} \in \mathcal{W}_\Omega \right] \quad$
  \State $\mathcal{S}_\Omega \gets \{ s \mid (\mathbf{w}, s) \in \mathcal{H} \}$
  \While{$|\mathcal{H}| < K$}
    \State $\mathbf{w}_{\text{next}}, \bar{R}_{\max} \gets \textsc{ComputeNextWeight}(\mathcal{H})$  $\;$ \Comment{Section \ref{sec:iden_max_regret}}
    \If{$\bar{R}_{\max}=0$}
        \State \textbf{break}
    \EndIf
    \State $s^*(\mathbf{w}_{\text{next}}) \gets \textsc{ExactSolver}(\mathbf{w}_{\text{next}})$
    \State $\mathcal{S}_\Omega \gets \mathcal{S}_\Omega \cup \{ s^*(\mathbf{w}_{\text{next}}) \}$
    \State $\mathcal{W}_\Omega \gets \mathcal{W}_\Omega \cup \{\mathbf{w}_{\text{next}}\}$
    \State $\mathcal{H}.\text{append}(\mathbf{w}_{\text{next}}, s^*(\mathbf{w}_{\text{next}}))$
  \EndWhile
  \State $ \_\;, \bar{R}_{\max} \gets \textsc{ComputeNextWeight}(\mathcal{H})$ 
  \State \Return $\mathcal{S}_\Omega, \mathcal{W}_\Omega, \bar{R}_{\max}$
\end{algorithmic}
\end{algorithm}

\subsection{Identifying Weights of Maximum Bounded Regret}
\label{sec:iden_max_regret}
Observe that at any given weight \(\mathbf{w} \in \mathcal{W}\), \(U_{\Omega}(\mathbf{w})\) and \(L_{\Omega}(\mathbf{w})\) can each be determined by a single active hyperplane. Specifically, these hyperplanes correspond to the individual linear terms \(w_i f_i(s_k)\) and \(u(\mathbf{w}_k) \frac{w_j}{w_{k,j}}\) that define the bounds. To compute the weight with maximum bounded regret, we formulate a mixed-integer linear program (MILP). We introduce binary variables that identify which hyperplanes are active. The objective maximizes the regret gap \(\bar{U} - \bar{L}\), where the scalar variables \(\bar U\) and \(\bar L\) represent the values of \(U_{\Omega}(\mathbf{w})\) and \(L_{\Omega}(\mathbf{w})\) at optimality. To enforce these activation constraints, we use standard big-\(M\) techniques from mixed-integer linear programming. The resulting formulation is given below, where \(i, j \in \{1, \dots, n\}\) index the objectives, and \(k \in \{1, \dots, |\mathcal{H}|\}\) indexes the evaluated samples such that \(\mathbf{w}_k\) is the \(k\)-th sampled weight and \(s_k = s^*(\mathbf{w}_k)\) is its corresponding solution. In each constraint, \(M>0\) is a sufficiently large big-\(M\) constant (\(M \geq \frac{B}{\epsilon}\) is a safe value).
\begingroup
\allowdisplaybreaks[1]
\begin{align}
    \max_{\mathbf{w},\bar U,\bar L,a,c} \quad & \bar{U} - \bar{L} \nonumber \\
    \textrm{s.t.} \quad & \sum_{i=1}^n w_i = 1  \nonumber \\
    & w_i \ge \epsilon && \forall i  \nonumber \\
    & \bar{U} \le w_i f_i(s_k) + M(1 - a_{k,i}) && \forall i, \forall k \label{eq:milp_U_bound} \\
    & \sum_{i=1}^n a_{k,i} = 1 && \forall k \label{eq:milp_a_sum} \\
    & \bar{L} \ge u(\mathbf{w}_k)\frac{w_j}{w_{k,j}} - M(1 - c_{k,j}) && \forall j,\forall k \label{eq:milp_L_bound} \\
    & \sum_{j=1}^n c_{k,j} = 1 && \forall k \label{eq:milp_c_sum} \\
    & a_{k,i}, c_{k,j} \in \{0, 1\} && \forall i, \forall j, \forall k \nonumber
\end{align}
\endgroup

The constraints \eqref{eq:milp_U_bound} and \eqref{eq:milp_a_sum} represent the upper bound \(U_{\Omega}(\mathbf{w})\). For a fixed weight \(\mathbf{w}\), \(a_{k,i}\) can select each sample's largest weighted objective, and since \(\bar{U}\) cannot exceed any of these values, its largest feasible value is their minimum, yielding \(U_{\Omega}(\mathbf{w})\). Similarly, the constraints \eqref{eq:milp_L_bound} and \eqref{eq:milp_c_sum} represent the lower bound \(L_{\Omega}(\mathbf{w})\). The variables \(c_{k,j}\) can select each sample's smallest scaled term; since \(\bar{L}\) must be at least as large as each of these values, its smallest feasible value is their maximum, yielding \(L_{\Omega}(\mathbf{w})\). Thus, maximizing \(\bar U-\bar L\) over \(\mathcal{W}\) yields the maximum bound gap. We note that this certificate requires a global MILP optimum.

\subsection{WM-MRPS Runtime Complexity}
Given a budget of \(K\), Algorithm \ref{alg:wm‐mrps} makes up to \(K\) calls to the WM solver. Let \(T_{\text{solver}}\) denote the runtime to solve \eqref{eq:wm_problem}. The solver contributes \(O(K \cdot T_{\text{solver}})\) to the total runtime. The MILP requires at most \(2nK\) binary variables; enumerating their \(2^{2nK}\) assignments gives a worst-case solution procedure. Evaluating each assignment reduces to a standard polynomial-time LP, which we denote as \(P(n, K)\). Therefore, the runtime of Algorithm \ref{alg:wm‐mrps} is \(O(K \cdot ( T_{\text{solver}} + 2^{2nK}\cdot P(n , K)))\).

\section{Numerical Results}
\label{sec:results}
\begin{figure*}[t]
    \centering
    \includegraphics[width=0.88\textwidth]{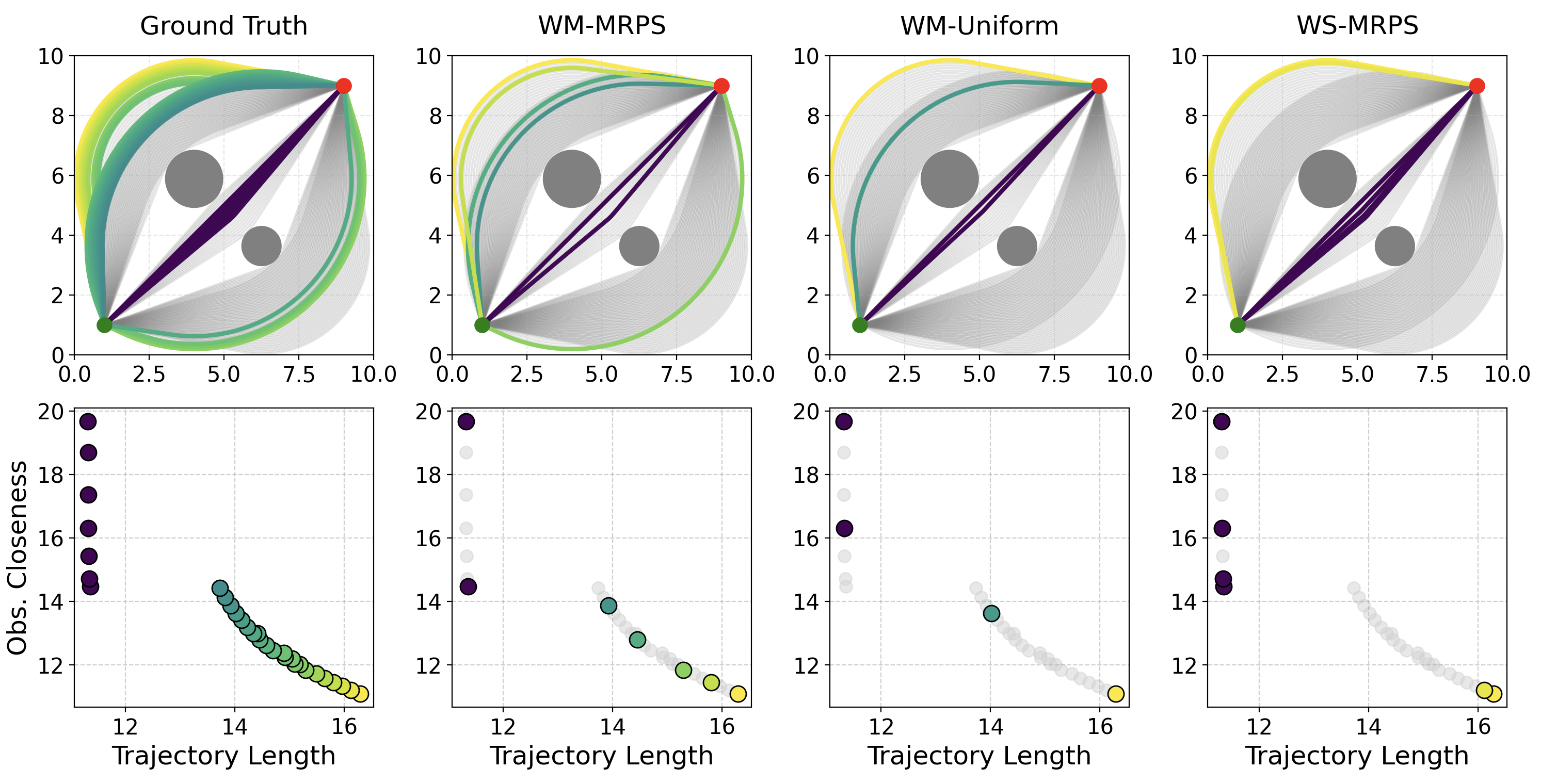}
    \caption{Sample solutions for Case Study 1: Dubins Trajectories. Pareto-optimal solutions (top) and the corresponding objective vectors (bottom) are shown for \(K = 7 \; (n + 5)\) queries. Ground truth shows the full set of Pareto-optimal solutions in the finite trajectory library.}
    \label{fig:dubins_results}
\vspace{-4mm}
\end{figure*}

\subsection{Simulation Setup}
We compare WM-MRPS against two baselines: uniform random sampling in the weight space \cite{qingfu_zhang_moead_2007, yi_morrf_2015, wilde_active_2020}, and WS-MRPS \cite{botros-mrps}, a regret-sampling approach designed for the WS scalarization. Each algorithm initializes its sample set with perturbed basis weight vectors (with \(\epsilon = 10^{-4}\)). We consider varying budgets \(K \geq n\) where \(n\) is the number of objectives. \(K\) counts planning queries, including repeated solutions.

In each case study, we evaluate how well the returned sample solution set represents the trade-off space using estimated maximum regret over \(\mathcal{W}\). Since evaluating the entire weight space is intractable, we estimate this quantity using a large set of uniformly sampled evaluation weights. We use 1000 weights in Case Study 1 and 500 in Case Studies 2 and 3. For each evaluation weight, we obtain a reference cost for the WM problem in \eqref{eq:wm_problem}, compute the minimum WM cost over the returned sample set, and subtract the reference cost. We report the maximum difference (regret) over the evaluation weights. We also assess the tightness of the WM-MRPS upper bound on its regret, \(\bar{R}_{\max}\), by comparing it with the estimated maximum regret.

To assess whether improvements in WM regret translate into improved objective-space coverage, we also evaluate \(\mathcal{S}_{\Omega}\) using inverted generational distance (IGD) \cite{coello2004study} at the largest budget in each case study. This is defined as the average distance from each point in a densely sampled reference front to the nearest objective vector of a solution in \(\mathcal{S}_{\Omega}\). In each case study, we use the same number of weights to construct the reference front as we use to estimate maximum regret. 

\subsection{Case Study 1: Dubins Trajectories}
First, we consider a simple planning task with Dubins trajectories \cite{botros-mrps}. We construct a finite library of feasible solutions between the start and goal states. The objectives are to minimize trajectory length and obstacle proximity. Pareto-optimal solutions are selected by evaluating the objectives of each candidate in the library.

Figure \ref{fig:dubins_results} illustrates the qualitative differences between the three algorithms for \(K = n + 5\). In this instance, WM-MRPS generates trajectories that span all homotopy classes in the ground-truth set and provides more complete coverage of the Pareto front. Uniform sampling exhibits poor sample efficiency, returning only four unique solutions because multiple of its weight samples map to identical paths. Although WS-MRPS finds seven unique solutions, it cannot explore non-convex regions of the Pareto front and therefore misses certain trade-offs and trajectories.

\begin{figure}[t]
    \centering
    \includegraphics[width=0.86\columnwidth]{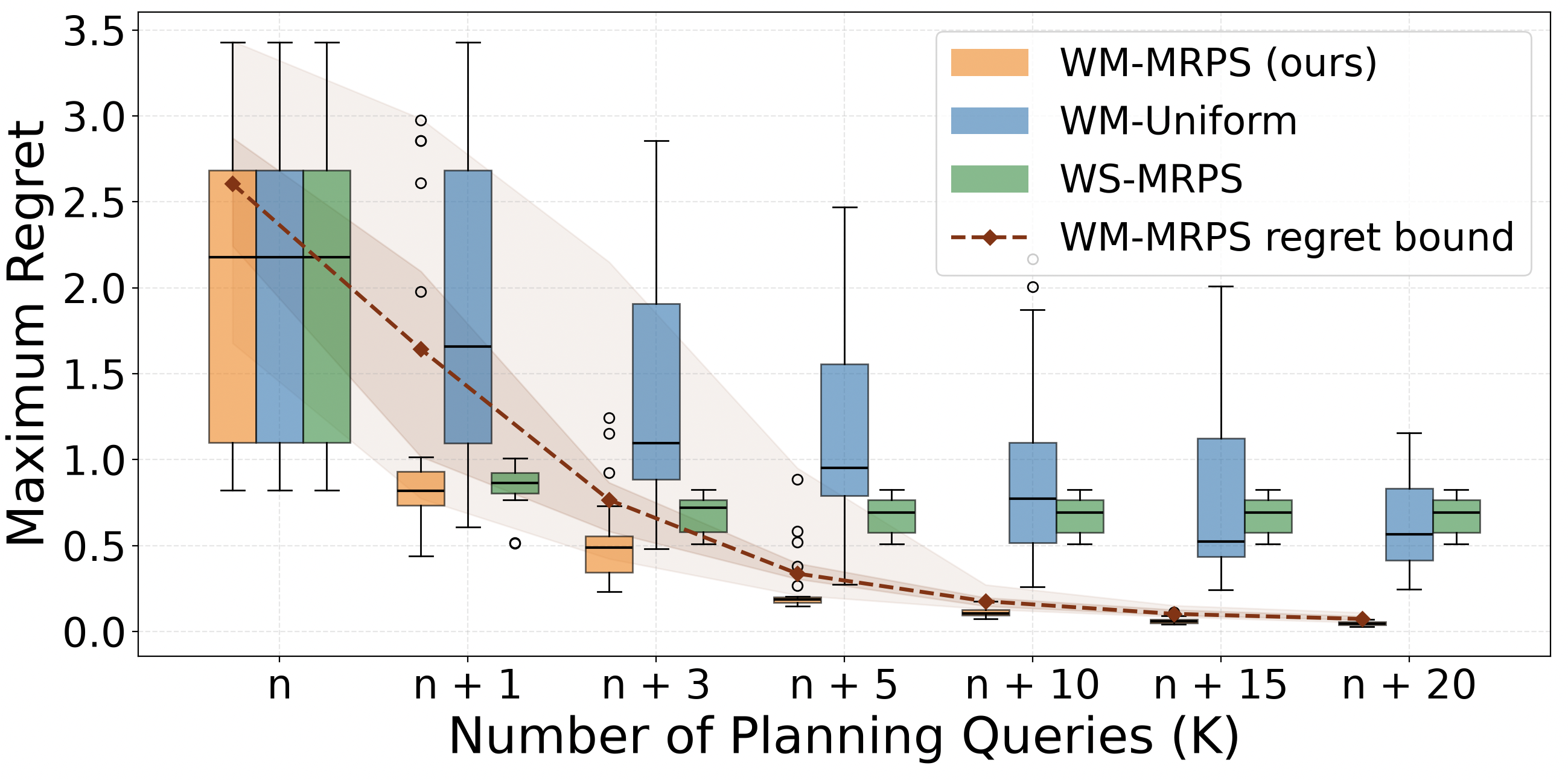}
\caption{Results for Case Study 1: Dubins Trajectories. Box plots show estimated maximum WM regret (25 trials). The dashed line shows the median WM-MRPS regret bound, and the dark and light bands show its interquartile and full ranges, respectively.}
    \label{fig:dubins_regret_results}
    \vspace{-2mm}
\end{figure}

We also quantitatively evaluate each algorithm across 25 trials, generating a new problem instance in each trial by randomizing start and goal locations. We summarize the results in Figure \ref{fig:dubins_regret_results}. After initialization, WM-MRPS achieves lower estimated regret than WM-Uniform. With just \(n + 3\) planning queries, WM-MRPS achieves regret comparable to that of WM-Uniform with \(n + 20\) queries. WM-MRPS and WS-MRPS achieve similar median regret at \(n + 1\). However, beyond \(n + 3\), WS-MRPS stagnates because it cannot sample solutions in non-convex regions of the Pareto front, leaving certain trade-offs underrepresented. Figure \ref{fig:dubins_regret_results} also compares the estimated regret of WM-MRPS with its theoretical upper bound. We observe that the mean gap between both quantities drops from \(0.58\) at \(K = n\) to \(0.02\) at \(K = n + 20\).

Over the 25 trials for \(K = n + 20\), we also evaluate objective-space coverage (see Table \ref{tab:solution_diversity}). We observe that WM-MRPS exhibits a mean IGD 6.5\(\times\) and 8\(\times\) lower than WM-Uniform and WS-MRPS, respectively, indicating smaller average distances to the library reference front.

\subsection{Case Study 2: Informative Path Planning} 
In this simulation study, we consider an informative path planning (IPP) task, motivated by applications such as environmental monitoring \cite{rayas_fernandez_informative_2022} and search and rescue \cite{meera_obstacle-aware_2019}. We model IPP as a multi-objective orienteering problem on a fully connected graph \(G=(V, E)\) with 15 nodes. Each node has an associated information gain, and each edge has a risk inversely proportional to its distance from environmental hazards. We formulate a MILP to optimize information collected, distance travelled and accumulated risk. The robot must start and end at a designated depot within a distance budget of 50. Figure~\ref{fig:test_instances} shows a sample solution set with \(K = n + 1\) planning queries.

\begin{figure}[t]
\centerline{\includegraphics[width=0.87\columnwidth]{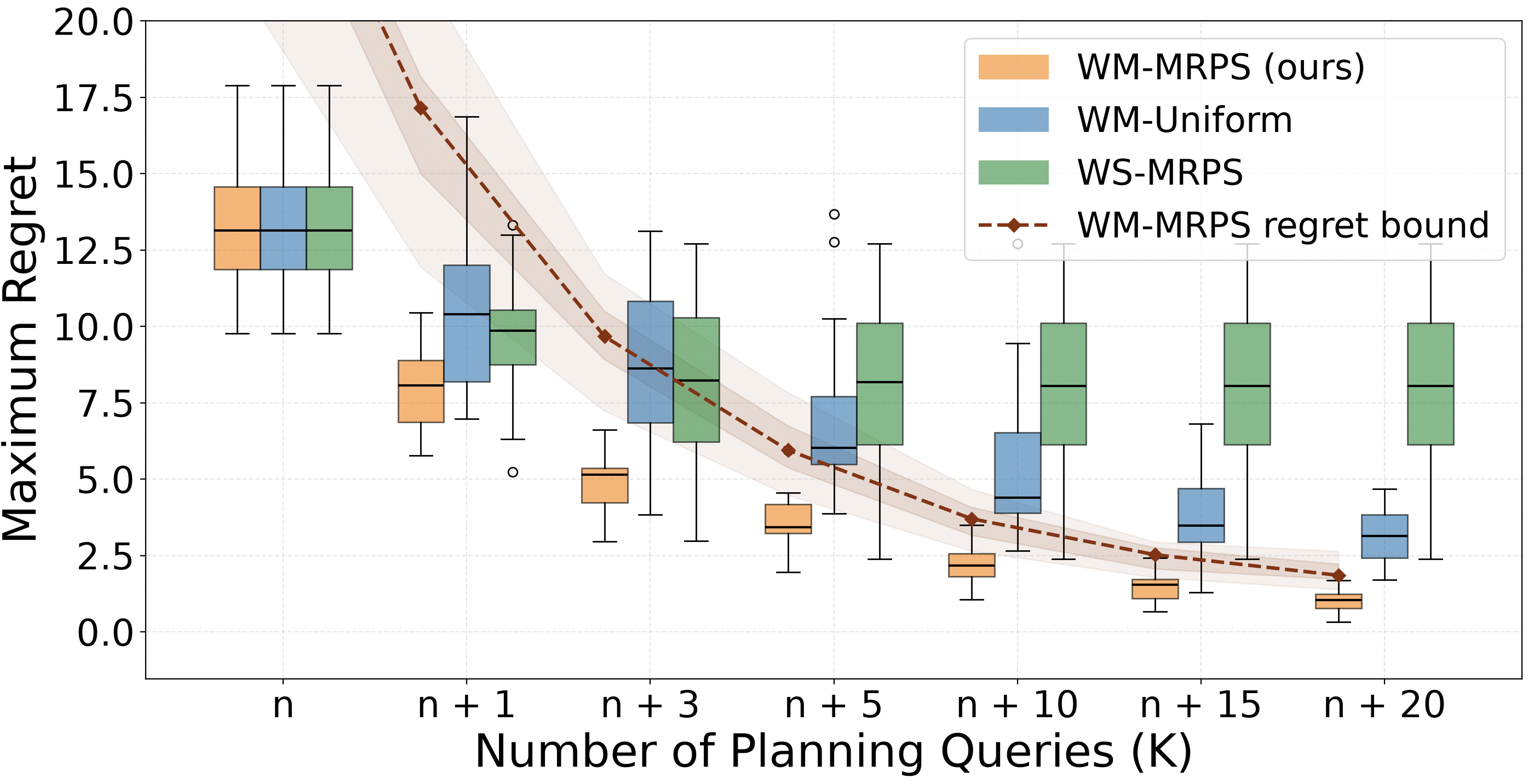}}
\caption{Box plots show estimated maximum WM regret for Case Study 2: Informative Path Planning (25 trials). The dashed line shows the median WM-MRPS regret bound, and the dark and light bands show its interquartile and full ranges, respectively.}
\label{fig:ipp_regret_results}
\vspace{-3mm}
\end{figure}

We analyze maximum regret across varying budgets by conducting 25 trials with randomized node locations and information rewards under a fixed underlying risk map. Figure \ref{fig:ipp_regret_results} summarizes the results. We observe that WM-MRPS exhibits lower regret than both WM-Uniform and WS-MRPS after initialization. The plateau in regret for WS-MRPS is consistent with the presence of unsupported trade-offs and highlights the value of the WM scalarization for generating representative sample sets. Figure~\ref{fig:ipp_regret_results} also shows that the gap between the WM-MRPS regret bound and its estimated maximum regret is initially large but narrows rapidly with additional queries.

Examining objective-space coverage (see Table \ref{tab:solution_diversity}), we observe that WM-MRPS exhibits a mean IGD 2.2\(\times\) and 6\(\times\) lower than WM-Uniform and WS-MRPS. 

\subsection{Case Study 3: Outdoor Navigation} 
\begin{figure}[t]
  \centering

  \begin{subfigure}[t]{0.47\linewidth}
    \centering
    \includegraphics[width=0.95\columnwidth]{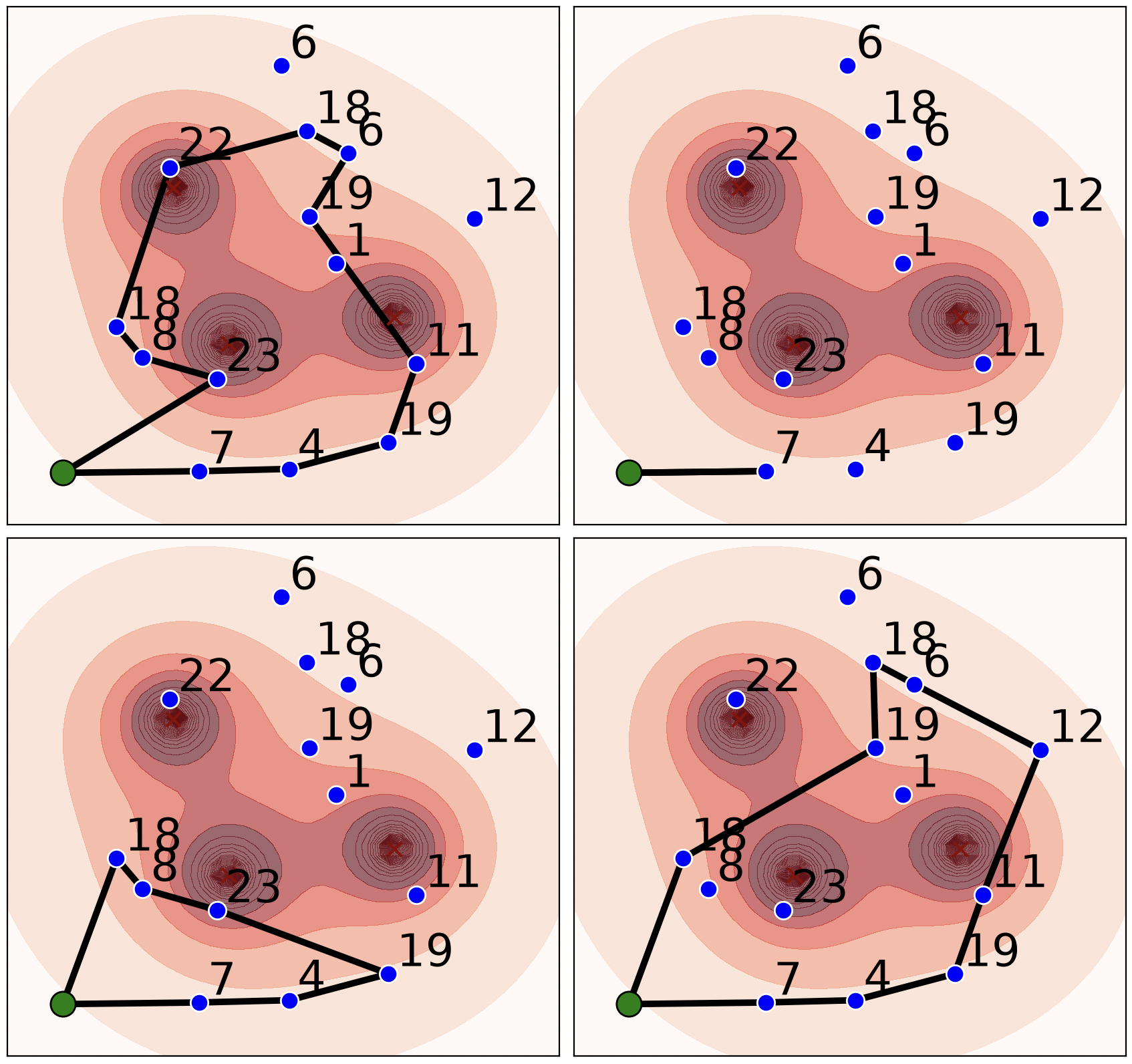}
  \end{subfigure}\hfill
  \begin{subfigure}[t]{0.47\linewidth}
    \centering
    \includegraphics[width=0.95\columnwidth]{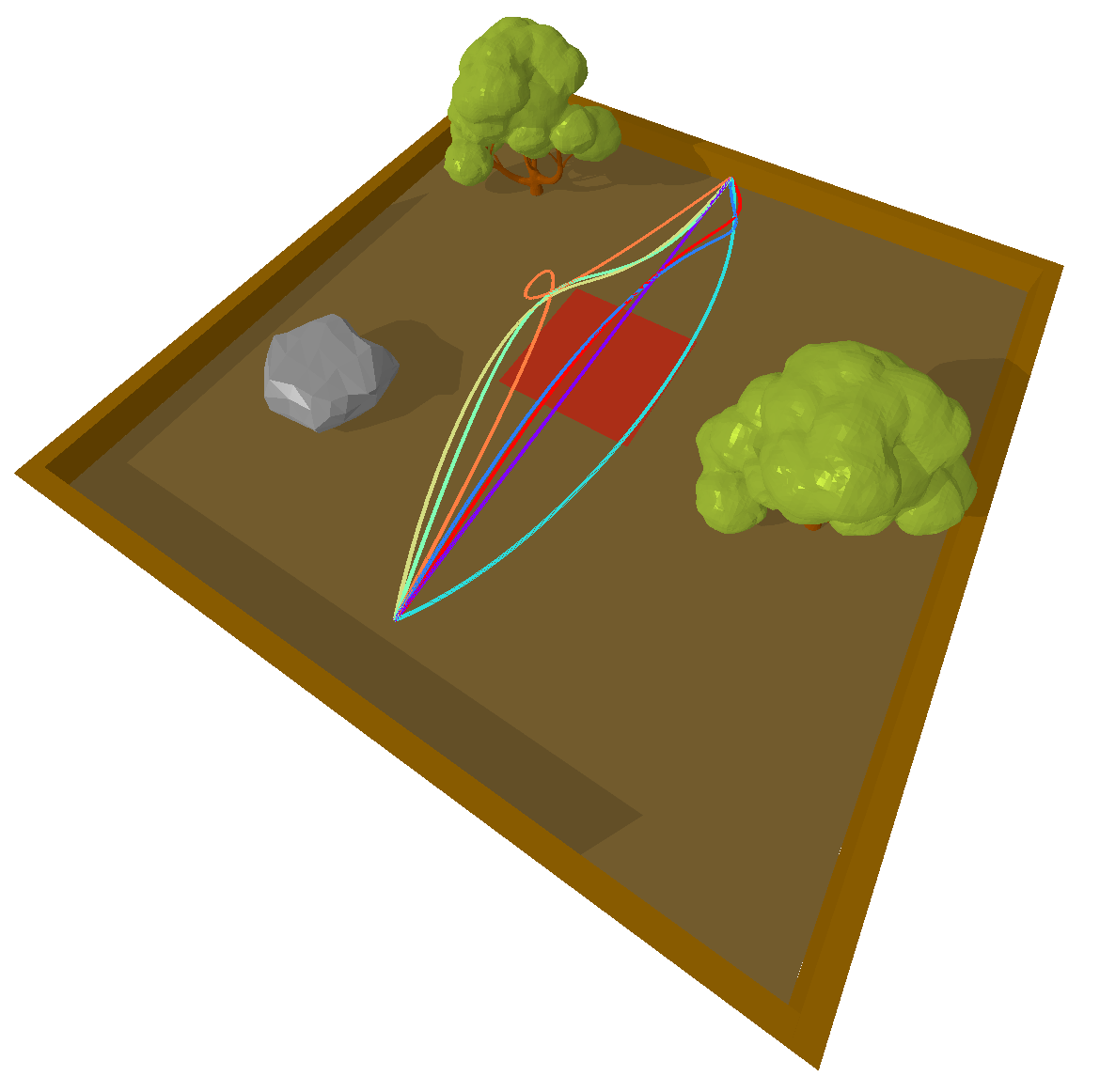}
  \end{subfigure}
  \caption{Sample solution sets generated by WM-MRPS. The left image illustrates paths for Case Study 2 (Informative Path Planning). Node labels indicate information gain, while the heat map visualizes risk, with darker regions indicating higher risk. The right image illustrates Case Study 3 (Outdoor Navigation). The red bounding box indicates a communication dead zone.} 
  \label{fig:test_instances}
\vspace{-2mm}
\end{figure}

In our final simulation study, we consider a robot navigating an outdoor environment \cite{sivashangaran2023autovrl}, while optimizing four objectives: trajectory length (via a quadratic surrogate), proximity to rocks, proximity to trees, and communication robustness. Motivated by \cite{ren_multi-objective_2022}, we model communication loss by penalizing travel through a designated zone. We pose the task as a continuous-space motion planning problem parameterized by fourth-degree B\'ezier curves and formulate a non-convex mixed-integer program to optimize the control points. Figure \ref{fig:test_instances} shows a sample solution set with \(K = n + 3\). 

Solving a non-convex mixed-integer program is computationally difficult; therefore, we allow suboptimal solutions via a 15s timeout per optimization call. We replace WS-MRPS with WS-MRPS-S, which \cite{botros-mrps} introduces for suboptimal WS solvers. This experiment evaluates applying WM-MRPS (designed for optimal solvers) directly to
problems solved suboptimally. We report maximum WM cost differences relative to reference solves, and since suboptimal solves violate the assumptions of Theorem \ref{thm:upper_bound_regret}, we omit \(\bar R_{\max}\).

\begin{figure}[t]
\centerline{\includegraphics[width=0.85\columnwidth]{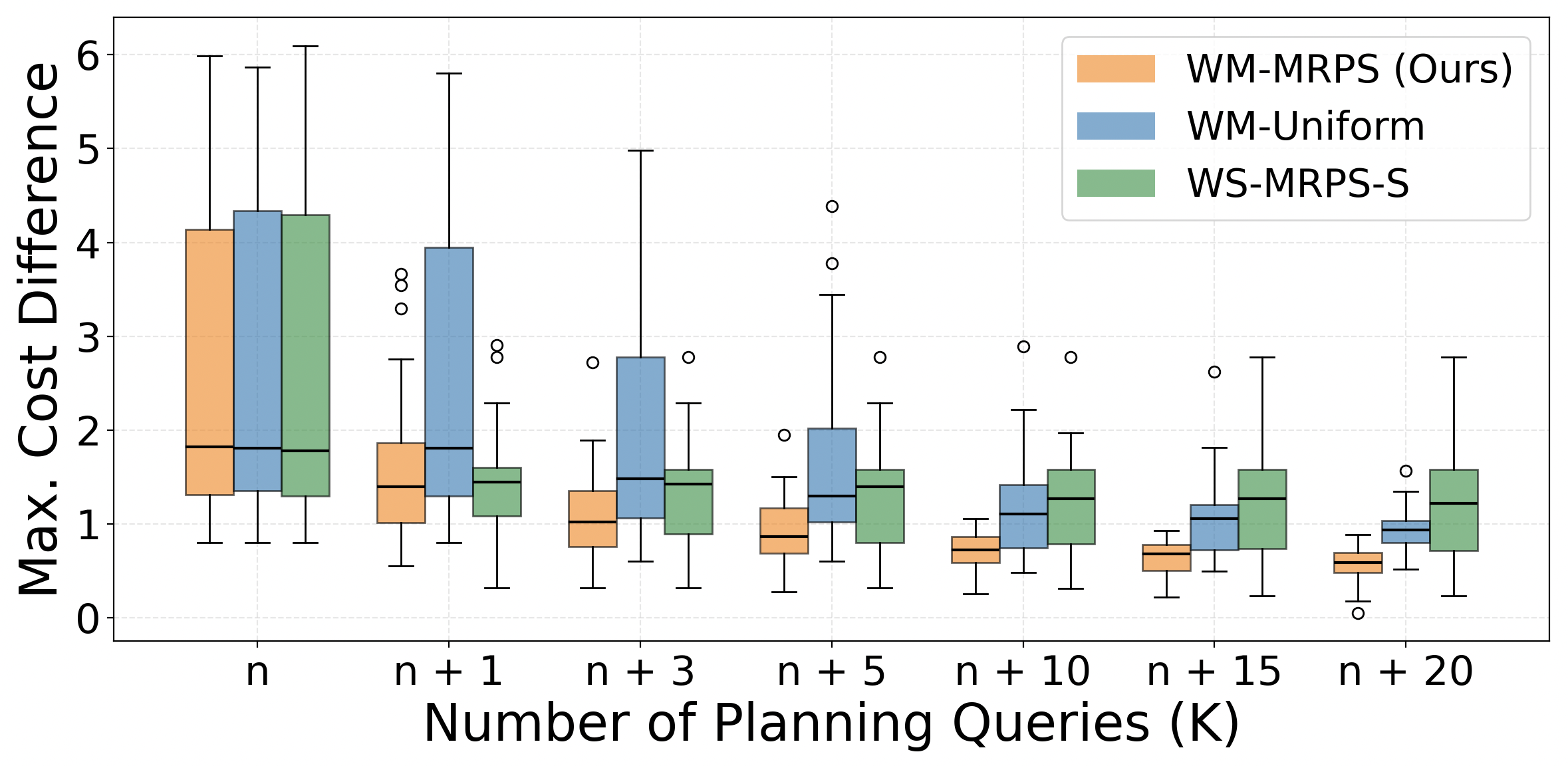}}
\caption{Box plots show maximum WM cost differences relative to reference solves for Case Study 3: Outdoor Navigation (15 trials).}
\label{fig:outdoor-regret-results}
\vspace{-3mm}
\end{figure}

We perform 15 trials with randomized start and goal locations. We summarize maximum WM cost differences in Figure \ref{fig:outdoor-regret-results}. After initialization, WM-MRPS generally shows lower cost differences relative to the reference solves. With seven queries (\(n + 3\)), WM-MRPS performs comparably to both baselines at 24 queries (\(n + 20\)).

Lastly, we evaluate objective-space coverage (see Table \ref{tab:solution_diversity}). WM-MRPS exhibits a mean IGD of 0.09, compared with 0.11 for WM-Uniform and 0.12 for WS-MRPS-S.

\subsection{Computation Times}
We report runtimes for budgets \(K = n\) to \(K = n + 20\). For case study 1, the runtime ranges from ~0.003 to 0.6s; for case study 2, from ~0.6 to 16s; and for case study 3, from ~54 to 340s. Runtime includes WM planning and regret-sampling computation. The regret-sampling overhead ranges from ~0.002 to 7.8s across all experiments and budgets. These runtimes highlight the importance of sample efficiency when individual planning queries are computationally expensive.

\begin{table}[t]
\centering
\caption{Sample set objective-space coverage for \(K=n+20\). WS-MRPS-S is used in Case Study 3. We report mean IGD $\pm$ standard deviation.}
\label{tab:solution_diversity}
\setlength{\tabcolsep}{3pt}
\small
\begin{tabular}{lccc}
\toprule
& \multicolumn{3}{c}{IGD $\downarrow$} \\
\cmidrule(lr){2-4}
Case Study
& WM-MRPS (Ours)
& WM-Uniform
& WS-MRPS \\
\midrule
Case Study 1
& $\mathbf{0.02 \pm 0.01}$
& $0.13 \pm 0.06$
& $0.16 \pm 0.07$ \\

Case Study 2
& $\mathbf{0.04 \pm 0.01}$
& $0.09 \pm 0.03$
& $0.24 \pm 0.10$ \\

Case Study 3
& $\mathbf{0.09 \pm 0.02}$
& $0.11 \pm 0.03$
& $0.12 \pm 0.02$ \\
\bottomrule
\end{tabular}
\vspace{-1.5mm}
\end{table}

\section{Conclusion}
In this paper, we studied the general problem of computing representative sample sets for multi-objective robot planning problems. We proposed a greedy algorithm that iteratively identifies a weight with maximum bounded regret and adds its corresponding solution to the sample set. Across extensive simulations, we demonstrated our approach's sample efficiency and its ability to approximate the trade-off space, outperforming relevant baselines. In future work, we plan to extend the framework to both suboptimal solvers and stochastic applications, adapting techniques from \cite{botros-mrps}. We also plan to explore more efficient methods to solve for the weight of maximum bounded regret.

\bibliographystyle{IEEEtran}
\bibliography{citations}

\end{document}